\documentclass[11pt,a4paper]{article}
\usepackage[T1]{fontenc}
\usepackage[utf8]{inputenc}
\usepackage{lmodern}
\usepackage{microtype}
\usepackage{geometry}
\usepackage{amsmath,amssymb,amsthm,mathtools,booktabs,tabularx,graphicx,xcolor}
\usepackage{array,multirow}
\usepackage{enumitem}
\usepackage{caption}
\usepackage{float}
\usepackage{fancyhdr}
\usepackage{titlesec}
\usepackage{url}
\usepackage[colorlinks=true,urlcolor=blue!55!black,citecolor=blue!50!black,linkcolor=blue!50!black]{hyperref}
\definecolor{Ink}{HTML}{17304C}
\definecolor{Accent}{HTML}{126A72}
\definecolor{Slate}{HTML}{586675}
\definecolor{Rule}{HTML}{D8E1E8}
\hypersetup{pdftitle={Quality-Aware Multiscale Solar Filament Instance Segmentation: Candidate Selection, Refinement, and Panoptic-Quality Analysis},pdfauthor={Prithivraj Selvakumar; Lighittha PR},pdfsubject={Solar filament instance segmentation; MAGFiLO; Panoptic Quality; reproducibility}}
\titleformat{\section}{\large\bfseries\color{Ink}}{\thesection}{.75em}{}
\titleformat{\subsection}{\normalsize\bfseries\color{Ink}}{\thesubsection}{.75em}{}
\titlespacing*{\section}{0pt}{15pt}{7pt}
\titlespacing*{\subsection}{0pt}{10pt}{5pt}
\setlist[itemize]{topsep=4pt,itemsep=2pt,leftmargin=18pt}
\setlist[enumerate]{topsep=4pt,itemsep=2pt,leftmargin=22pt}

\newcommand{\Halpha}{H$\alpha$}
\newcommand{\pq}{\mathrm{PQ}}
\newcommand{\sq}{\mathrm{SQ}}
\newcommand{\rqual}{\mathrm{RQ}}
\newcommand{\IoU}{\operatorname{IoU}}

\newcommand{\fp}{\mathrm{FP}}
\newcommand{\fn}{\mathrm{FN}}
\newtheorem{proposition}{Proposition}
\begin{document}
\begin{center}
{\LARGE\bfseries\color{Ink} Quality-Aware Multiscale Solar Filament\\[3pt] Instance Segmentation}\par\vspace{5pt}
{\large\color{Accent} Candidate Selection, Selective Refinement, and Panoptic-Quality Analysis}\par\vspace{14pt}
{\normalsize\bfseries Prithivraj Selvakumar$^{1,\dagger}$ \qquad Lighittha PR$^{1,\dagger,*}$}\par\vspace{5pt}
{\small $^1$School of Electronics Engineering, Vellore Institute of Technology, Chennai, India}\par\vspace{3pt}
{\small $^{\dagger}$Equal contribution \quad $^*$Corresponding author: \href{mailto:ligpersonalmail@gmail.com}{ligpersonalmail@gmail.com}}\par\vspace{3pt}
{\small Prithivraj Selvakumar: \href{mailto:theprithivrajs@gmail.com}{theprithivrajs@gmail.com}}\par\vspace{7pt}
{\footnotesize\color{Slate} Research preprint \quad $\cdot$ \quad December 2026}
\end{center}
\vspace{-5pt}
\noindent\colorbox{blue!3}{\begin{minipage}{\dimexpr\textwidth-2\fboxsep\relax}
\vspace{6pt}\noindent\textbf{Abstract.}\quad
Reliable solar filament delineation in 2048$\times$2048 Global Oscillation Network Group (GONG) H$\alpha$ observations requires both accurate boundaries and one-to-one filament identity. A quality-aware pipeline is examined that combines complementary whole-disk and native-window YOLO11m-seg detectors, non-overlapping candidate arbitration, an engineered 69-feature quality ensemble, and selective prompt-guided mask refinement. A preserved 1,093-instance competition submission received an author-confirmed rounded public Panoptic Quality (PQ) of 0.39. Separately, fixed-checkpoint comparisons on 51 historically reused labeled observations spanning 46 acquisition days yield local PQ 0.45888 (SQ 0.67991, RQ 0.67492). Removing learned selection decreases local PQ by 0.00990, and removing mask refinement decreases it by 0.01199; these changes are system-policy contrasts, not independent-test generalization estimates. A formal identity for PQ gives an exact marginal criterion for accepting an additional instance, explaining the cost of spurious and duplicate predictions without assuming calibrated detector scores. Three-seed quality-estimator refits identify cross-detector support and H$\alpha$ appearance as useful representations, whereas tiny filaments remain difficult (recall 0.568 below 1,000 pixels). A transparent accounting of unsuccessful candidate-recovery alternatives and evaluation limits delineates the strengths and boundaries of the method.
\vspace{6pt}
\end{minipage}}\par\vspace{8pt}

\section{Introduction}
Solar filaments are elongated, often fragmented dark features observed in absorption on the solar disk in \Halpha{} imagery. Their morphology encodes aspects of magnetically supported solar plasma and motivates automated measurements across long observational records. Yet operationally useful delineation is difficult: filaments can be faint and narrow, the solar background varies across instruments and observing conditions, and multiple annotations of the same scene can differ in extent and instance identity \cite{magfilo,diercke2024}.

The MAGFiLO dataset supplies expert-annotated filament polygons, spines, and related metadata \cite{magfilo}. The Solar Filament Segmentation Challenge 2026 casts the problem as image-level \emph{instance} segmentation, with Panoptic Quality (PQ) as its central performance measure \cite{challenge,kirillov2019}. This distinction is consequential. A visually persuasive foreground map may merge adjacent filaments, split one filament into multiple objects, or add false structures; each error can reduce instance PQ even if the pixelwise overlap looks reasonable.

A robust system must address three distinct decisions: identifying plausible objects over multiple spatial scales, selecting a consistent set of filament instances, and refining geometry without distorting recognized structures. The examined method combines these decisions using separately trained detectors, an explicitly ranked candidate pool, and gated correction. The resulting contribution lies in the integrated policy and its component-level analysis, rather than a claim of a new backbone architecture or the best overall competition performance.

The study contributes (i) a precisely specified, quality-aware, multiscale instance-decoding pipeline; (ii) a decision-oriented derivation from the standard PQ metric and a disjointness property for sequential arbitration, clarifying the mathematics behind conservative instance selection; and (iii) controlled local component contrasts, descriptive day-cluster uncertainty, feature-family refits, instance-size analysis, and negative evidence for additional candidate streams. The theoretical results apply to the stated PQ definition; the measured effects apply to the historical audit rather than an unseen deployment distribution.

\section{Related work and study position}
Filament extraction has a long history of thresholding, morphological analysis, and supervised detection. Recent work combines deeper representations with structure-preserving postprocessing. For example, Diercke \emph{et al.} address \Halpha{} filament detection through semi-supervised learning \cite{diercke2024}; Hu \emph{et al.} study multiscale semantic segmentation and subsequent spatial integration \cite{hu2026}. Such pipelines emphasize pixelwise morphology and often use different datasets or endpoints, so their headline metrics cannot be substituted for MAGFiLO instance PQ.

MAGFiLO supports direct per-filament evaluation across a diverse collection of GONG observations \cite{magfilo}. Parallel 2026 efforts demonstrate several directions: Agustian and Faurina combine a multiscale transformer with structure-aware processing \cite{agustian2026}; Oh \emph{et al.} study synthetic filament geometry across instruments and quantify development-set precision--recall tradeoffs \cite{oh2026}; Riccio combines native-resolution semantic maps, detector-derived instance evidence, and utility-based selection in a first-place challenge system \cite{riccio2026}. These contemporaneous works share the general lesson that appearance, instance identity, and decoding policy interact, but they use different training protocols, splits, and sometimes scoring implementations. Reported cross-paper PQ values are therefore not treated as controlled comparisons.

The distinguishing scope is a fixed-checkpoint system analysis: identity of the scored artifact is preserved, individual inference policies are removed under otherwise unchanged learned weights, and additions that degrade recognition quality are explicitly analyzed. This is systems-level empirical evidence, not a claim that any particular feature design is universally optimal.

\section{Data, evidence hierarchy, and local evaluator}
\subsection{Observations and partitions}
The competition package provides 707 labeled development observations and 180 unlabeled competition-test images at $2048\times2048$ resolution \cite{challenge}. The labeled records may contain multiple expert versions of a physical solar observation. All references to train, calibration, and audit scenes are tied to image identity, not to individual annotation polygons. In the reconstructed evidence pipeline, scene stems identify physical observations and dates are inferred from the leading eight filename digits. Filament polygons are rasterized individually; expert versions are retained for the local matching calculation rather than merged into one semantic mask.

The archived detector training used 603 observations and excluded 104 observations grouped by acquisition day. The 104 were \emph{repeatedly examined during subsequent model development}. A later split allocated 53 to ranker calibration and 51 to a common audit, spanning 46 audit acquisition days. This partition helps avoid training a newly refitted ranker on the specific examples on which its reported mean is computed; it does \emph{not} restore a pristine prospective test. Throughout, the term ``historical audit'' denotes that population. Neither hidden competition-test annotations nor unpermitted test-label metadata are used in the described inference process.

\subsection{Instance matching and PQ}
For a given expert annotation version, let $P$ denote predicted nonoverlapping masks and $G$ the annotated masks. The historical local implementation forms an intersection-over-union matrix, computes a one-to-one Hungarian assignment, and calls a matched pair a true positive if $\IoU(p,g)>0.5$. With matched set $\mathcal{T}$ and unmatched counts $\fp,\fn$, its score is
\begin{equation}\label{eq:pq}
\pq = \frac{\sum_{(p,g)\in\mathcal{T}}\IoU(p,g)}{|\mathcal{T}|+\frac12|\fp|+\frac12|\fn|}
 = \underbrace{\frac{\sum_{(p,g)\in\mathcal{T}}\IoU(p,g)}{|\mathcal{T}|}}_{\sq}\;
 \underbrace{\frac{|\mathcal{T}|}{|\mathcal{T}|+\frac12|\fp|+\frac12|\fn|}}_{\rqual}.
\end{equation}
The recorded evaluator pools the relevant matched numerators and count contributions over expert versions; union-mask foreground Dice is calculated separately. \textbf{This archived local implementation has not been proven identical to the organizer's official evaluator in all matching or aggregation cases.} Hence local PQ values in this article and the public Kaggle display must not be interpreted as one directly pooled test estimate.

\subsection{Evidence boundaries and submission identity}
Two evidence sources are deliberately kept separate. The \emph{public leaderboard observation} describes an author-confirmed rounded Kaggle display for an archived output file; the \emph{historical local audit} describes measurements on labeled development observations used repeatedly during research. No final placement, hidden-test confidence interval, or direct equivalence of the local and official scoring implementations is asserted.

The preserved competition output contains 1,093 compressed run-length-encoded filament instances with columns \texttt{filament\_id} and \texttt{segmentation\_rle}. Its recorded SHA-256 digest is
\begin{center}
\footnotesize\ttfamily ac470fbfa0e2ca5f2d8a654d6c6bbaf549dd8980d040963ed8ba4821dc9ac329
\end{center}
The associated public PQ display was 0.39, rounded. Exact output equivalence after full re-inference of the 180 unlabeled competition scenes remains unverified.

\section{Quality-aware multiscale inference}
\begin{figure}[t]
\centering\includegraphics[width=\textwidth]{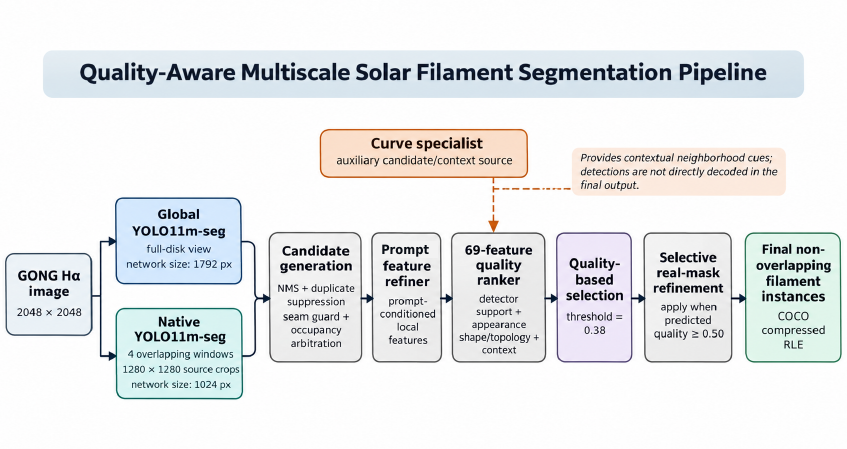}
\caption{Quality-aware multiscale system, drawn from the archived inference specification. Global and native detectors supply candidate masks; sequential arbitration yields disjoint candidates; the 69-feature quality estimator selects masks, and a conditional refiner updates eligible boundaries. A curvilinear specialist supplies context, but its proposal masks are excluded from the final scored decoder.}
\label{fig:pipeline}
\end{figure}

\subsection{Whole-disk and native-window proposals}
Two separately trained, solar-adapted YOLO11m-seg checkpoints \cite{ultralytics} provide complementary visual fields. The global branch accepts the full $2048^2$ observation resized for network inference at 1792 pixels, while the native branch runs over four $1280\times1280$ source-coordinate windows with starts at $(0,0)$, $(768,0)$, $(0,768)$, and $(768,768)$, each passed to its network at 1024 pixels. Each YOLO checkpoint contains 22,359,987 parameters. The recorded raw inference settings are confidence $0.08$, nonmaximum-suppression IoU $0.72$, class-agnostic NMS enabled, retina-resolution masks enabled, and \texttt{max\_det=120}. Prediction geometry is mapped back to the full-disk coordinate frame.

\subsection{Candidate filtering and non-overlap arbitration}
The frozen decoder applies distinct post-inference confidence thresholds: $0.24$ for global detections and $0.42$ for native-window detections. Masks smaller than 200 source pixels are rejected. To suppress window-edge artifacts, native predictions meeting an interior-crop-border condition within a 10-pixel tolerance are excluded. A $+0.08$ preference is added to native confidences \emph{only for candidate ordering}; it is not a probability calibration. A candidate is rejected if its mask IoU with any already retained source candidate exceeds $0.50$.

For each remaining candidate mask $M_i$ in descending selection order, let $U_{i-1}$ be the union of all already occupied pixels. The decoder retains the free region $F_i=M_i\setminus U_{i-1}$ only if
\begin{equation}\label{eq:occupancy}
 |F_i|\geq 200\quad\text{and}\quad |F_i|/|M_i|\geq0.45.
\end{equation}
The accepted free region becomes the instance mask and is added to $U_{i-1}$. This sequential occupancy rule prevents multiply assigned pixels, at the cost of introducing order sensitivity when candidate masks overlap.

\subsection{Prompt-derived evidence and instance-quality ranking}
An auxiliary prompt-guided encoder--decoder contributes image- and mask-derived features. Its input channels include grayscale intensity, contrast-limited adaptive histogram equalization, a binary prompt mask, and a local edge-magnitude image in a $320\times320$ crop. The auxiliary feature stage includes 15 candidate-quality and refinement-change descriptors. The final quality estimator extends this representation to an ordered 69-feature vector spanning detector confidence and cross-source support; local \Halpha{} intensity, contrast, gradient, and entropy; morphology and skeleton structure; and candidate location/neighborhood relationships. The serialized quality estimator consumes these features in a fixed recorded order.

The selected system retains a detector-origin candidate when its learned quality score $q_i\geq0.38$. The score is used as an \emph{empirical ranking quantity}, not as a calibrated probability of physical truth. A compact approximately 0.99-million-parameter curve specialist processes overlapping $768$-pixel views and can contribute contextual proposal information, but the frozen scored decoder does not automatically insert curve-origin objects. This distinction is important when interpreting the curve-addition ablation.

\subsection{Conditional real-error mask refinement}
For candidates already passing $q_i\geq0.38$, a separate prompt-conditioned, approximately 13.75-million-parameter real-mask refiner is applied only when $q_i\geq0.50$. The system includes area-ratio and prompt-overlap checks that reject overly aggressive modifications; occupancy clipping is repeated before final COCO compressed-RLE encoding. The resulting policy couples \emph{instance selection} to \emph{geometry correction}. Consequently, removing the quality module also affects which predictions reach the conditional refiner. That ablation measures a coupled system-policy contrast rather than the isolated causal effect of scalar quality prediction.

\section{Panoptic-quality decision analysis}
\label{sec:theory}
The local PQ definition permits an exact characterization of how instance count and matched overlap interact. The result is a property of the \emph{metric}, not a proof of optimality for the learned quality score.

\subsection{Exact candidate-admission condition}
Write $N=|P|$, $M=|G|$, and $S=\sum_{(p,g)\in\mathcal{T}}\IoU(p,g)$ for a nonempty prediction/reference comparison. Since every predicted or reference instance is either matched or unmatched, $\fp=N-|\mathcal{T}|$ and $\fn=M-|\mathcal{T}|$. Consequently,
\begin{equation}\label{eq:simplify}
\underbrace{|\mathcal{T}|+\tfrac12\fp+\tfrac12\fn}_{\text{PQ denominator}}=\frac{N+M}{2},\qquad \pq(P,G)=\frac{2S}{N+M}.
\end{equation}
\begin{proposition}[Marginal instance admission]\label{prop:admit}
Suppose a decoding change adds exactly one predicted instance, leaves the reference set fixed, and recomputes the one-to-one matches. If $\Delta S=S_{\mathrm{new}}-S$, then $\pq_{\mathrm{new}}>\pq_{\mathrm{old}}$ if and only if
\begin{equation}\label{eq:criterion}
\boxed{\quad \Delta S>\frac{\pq_{\mathrm{old}}}{2}.\quad}
\end{equation}
\end{proposition}
\noindent\textit{Proof.} With $C=N+M>0$, Eq.~\eqref{eq:simplify} gives $\pq_{\mathrm{old}}=2S/C$ and $\pq_{\mathrm{new}}=2(S+\Delta S)/(C+1)$. Cross-multiplication yields $C\Delta S>S$, equivalent to Eq.~\eqref{eq:criterion}. \hfill$\square$

The criterion is exact even when the new instance changes the one-to-one matching of existing objects: such changes are included in $\Delta S$. A spurious proposal with $\Delta S=0$ necessarily decreases PQ whenever the previous PQ is positive. Conversely, adding a correct mask is not automatically beneficial if it displaces a better existing match. The analogous deletion condition follows by replacing $C+1$ with $C-1$: removing one predicted instance improves PQ precisely when its associated loss of matched overlap is less than $\pq_{\mathrm{old}}/2$. For fixed instance count, boundary refinement increases PQ if and only if it increases $S$.

\begin{figure}[H]
\centering\includegraphics[width=.96\textwidth]{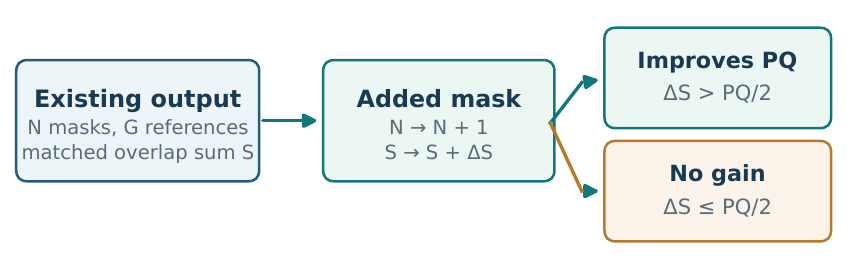}
\caption{Analytical interpretation of Eq.~\eqref{eq:criterion}. Adding an instance increases the normalization term regardless of correctness. It improves PQ only if the resulting increase in matched-IoU sum exceeds $\pq/2$; the relationship is exact for the specified PQ definition and is not a measured classifier-calibration curve.}
\label{fig:pqcriterion}
\end{figure}

\subsection{Quality ranking as a proxy for marginal utility}
The theoretical target for a candidate is its incremental matched-overlap contribution, $\Delta S$, conditional on the current accepted set and its potential rematching effects. If changes to existing matches are negligible and a proposal has match probability $\pi_i$ and conditional matched IoU $\mu_i$, then the \emph{approximation} $\mathbb{E}[\Delta S\mid x_i]\approx \pi_i\mu_i$ suggests admitting candidates when their expected contribution exceeds the current $\pq/2$. The actual quality estimator is not calibrated to $\pi_i\mu_i$, and the empirically selected cutoff $0.38$ must not be equated with the analytical PQ threshold. This decision-theoretic distinction explains why classifier confidence, morphological plausibility, and panoptic utility should not be conflated.

\subsection{Nonoverlapping output by sequential arbitration}
Let $U_0=\varnothing$ and suppose each accepted mask is $A_i=M_i\setminus U_{i-1}$, with $U_i=U_{i-1}\cup A_i$. For any $i<j$, $A_i\subseteq U_{j-1}$ whereas $A_j\cap U_{j-1}=\varnothing$. Hence $A_i\cap A_j=\varnothing$. The arbitration therefore guarantees pairwise disjoint output masks as a set-theoretic property. This guarantee does \emph{not} imply correct filament identity or optimal PQ: ordering may remove valid boundary pixels or divide a long filament incorrectly.

\section{Evaluation protocol}
The analysis compares twelve reconstructed configurations with deep checkpoint weights held fixed. No detector or refiner is retrained in the same-scene component comparison. A common 51-scene historical audit serves as the evaluation population, and all method scores use the same local matching procedure described in Eq.~\eqref{eq:pq}. The comparisons include single-source and two-source detection baselines, replacement quality policies, quality threshold changes, optional curve inclusion, and conditional-refinement alternatives. This design controls the inputs and checkpoints but remains subject to selection-on-a-reused-audit bias.

To describe within-audit sensitivity, 2,000 paired bootstrap replicates resample the 46 acquisition days, keeping all expert versions and method comparisons coupled within each selected day, and recompute pooled PQ. These percentile intervals are \emph{descriptive conditional intervals}. Even intervals excluding zero are not interpreted as prospective generalization tests, because many architectures, thresholds, and interventions had previously been examined during development.

Separately, histogram gradient-boosted and ExtraTrees-based quality estimators were refitted under seeds 2026, 2037, and 2048 using the 53-scene calibration population. Each feature-family exclusion retrains the quality estimators rather than zeroing trained inputs at inference. Reported variability reflects \emph{only the ranker refit}, not random restarts of all deep weights.

\section{Results}
\subsection{Frozen-component ablations}
\begin{table}[t]
\centering\caption{Same-scene historical-audit local PQ for all twelve fixed-checkpoint inference policies; $n=51$ scenes over 46 days. These are not twelve public leaderboard scores. The ``no ranker'' experiment also alters conditional-refinement eligibility.}
\label{tab:ablate}
\small
\begin{tabularx}{\textwidth}{@{}Xrrr@{}}
\toprule
Configuration & PQ & SQ & $\Delta$PQ vs. full method\\
\midrule
Always refine accepted masks & 0.459313 & 0.680546 & $+0.000433$\\
\textbf{Full quality-aware method} & \textbf{0.458880} & \textbf{0.679905} & ---\\
Without curve-derived context & 0.458397 & 0.679190 & $-0.000483$\\
Lower quality cutoff ($0.30$) & 0.457717 & 0.676836 & $-0.001163$\\
Add curve-origin candidate masks & 0.456719 & 0.680066 & $-0.002161$\\
Higher quality cutoff ($0.46$) & 0.455476 & 0.682043 & $-0.003404$\\
Without quality ranker & 0.448975 & 0.676552 & $-0.009905$\\
Without real-mask refiner & 0.446886 & 0.670329 & $-0.011994$\\
Earlier quality gate substituted & 0.444146 & 0.668354 & $-0.014734$\\
Two-detector fusion only & 0.436862 & 0.665936 & $-0.022018$\\
Global YOLO11m only & 0.433451 & 0.668868 & $-0.025429$\\
Native-window YOLO11m only & 0.363140 & 0.677861 & $-0.095740$\\
\bottomrule
\end{tabularx}
\end{table}
\begin{figure}[t]
\centering\includegraphics[width=.96\textwidth]{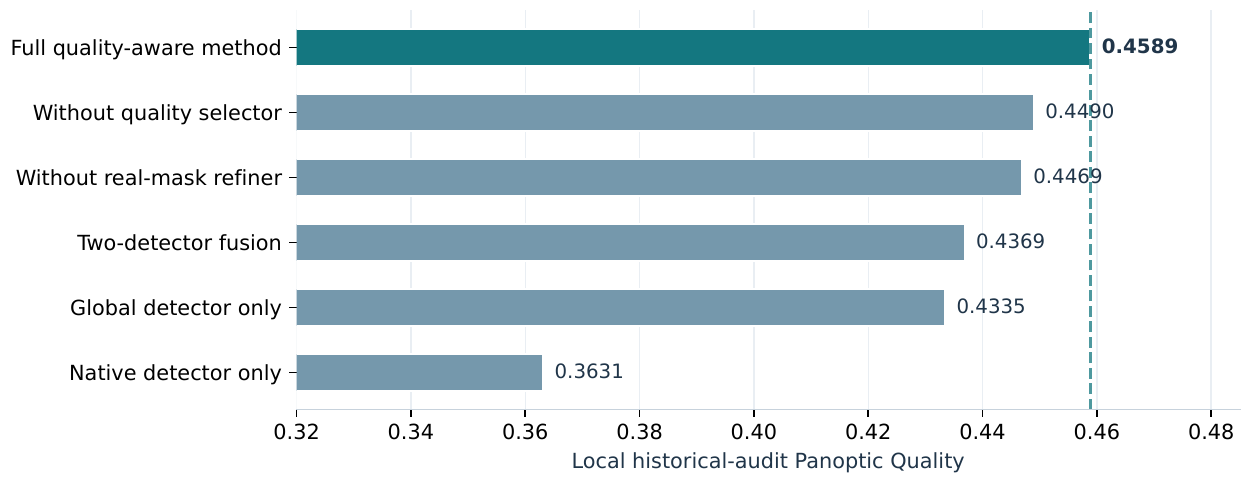}
\caption{Selected configurations from Table~\ref{tab:ablate}. The full reconstructed full method is marked by a dashed vertical guide; ``always refine'' has a small higher local point estimate but does not establish a superior generalizable policy.}
\label{fig:ablation}
\end{figure}

The reconstructed full system reaches local PQ $0.458880$, comprising SQ $0.679905$ and RQ $0.674917$. Pooled accounting across the available expert versions yields 409 matched instances, 164 false positives, and 230 false negatives; mean union-foreground Dice is $0.616415$. Single-source local PQ is $0.433451$ for the global detector and $0.363140$ for the native detector. The merged two-detector system increases PQ to $0.436862$ but accumulates 244 false positives despite recording 431 matched objects. The quality-and-refinement policy improves the recognition/overlap balance, illustrating why raw candidate recall is not sufficient.

Removing the real-mask refiner reduces local PQ by $0.011994$; removing the learned ranker and its associated gating policy reduces it by $0.009905$. Direct addition of curve-origin proposals worsens PQ by $0.002161$, and removing curve-derived context while leaving the original accepted-instance decoder intact changes local PQ by only $-0.000483$. The observed benefit of always refining every accepted candidate is $+0.000433$, too small and uncertain to motivate a superiority claim. All deltas are relative to the full historical-audit reconstruction, not to the public file's rounded 0.39 display.

\subsection{Paired day-cluster descriptive uncertainty}
\begin{figure}[t]
\centering\includegraphics[width=.96\textwidth]{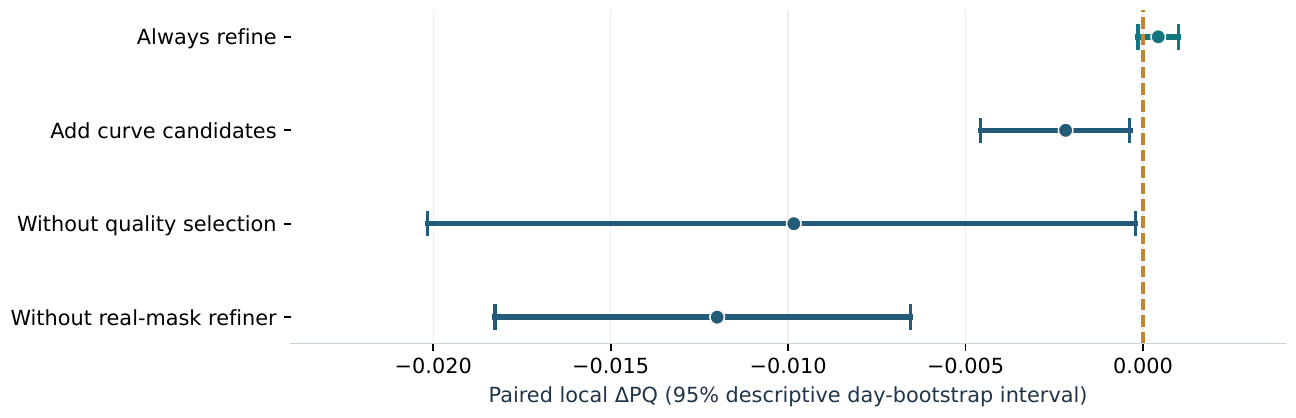}
\caption{Paired local PQ differences versus the full method, with 95\% percentile ranges from 2,000 acquisition-day-cluster bootstrap replicates. Because the audit was consulted repeatedly during model development, intervals are descriptive, not confirmatory tests of a prospective population effect.}
\label{fig:boot}
\end{figure}
Removal of the refiner produces an estimated difference near $-0.0120$ with a 95\% percentile range $[-0.01826,-0.00655]$. The ranker-policy removal gives an estimate near $-0.00984$ and interval $[-0.02016,-0.00021]$. Adding curve-origin masks yields approximately $-0.00218$ with interval $[-0.00458,-0.00037]$. The always-refine variant yields $+0.00043$ with interval $[-0.00014,+0.00099]$. These results are consistent with local improvements from selection and refinement, but the long record of historical model selection prevents attaching unqualified frequentist significance claims.

\subsection{Feature-family refits and ranking reliability}
\begin{table}[t]
\centering\caption{Historical-audit PQ after three independent refits of \emph{quality estimators only}. The original detector and refiner checkpoints remain frozen; variation is across ranker seeds.}
\label{tab:features}
\small
\begin{tabularx}{\textwidth}{@{}Xrr@{}}
\toprule
Quality-feature design & Mean PQ & SD\\
\midrule
All 69 features & 0.458923 & 0.000938\\
Without detector-support cues & 0.444527 & 0.000534\\
Without \Halpha{} appearance cues & 0.448959 & 0.000504\\
Without shape/topology cues & 0.457419 & 0.000932\\
Without neighborhood/context cues & 0.458944 & 0.000505\\
\bottomrule
\end{tabularx}
\end{table}

Eliminating detector-support features lowers the three-seed mean PQ by $0.014396$ relative to the all-feature refit; eliminating \Halpha{} appearance cues lowers it by $0.009964$. Excluding the chosen shape/topology family changes mean PQ by $-0.001504$ and excluding neighborhood/context by approximately $+0.000021$. These comparisons describe the \emph{marginal value of these encodings in the fitted rankers} and should not be translated into conclusions about the physical importance of solar topology.

A ten-bin reliability analysis on 763 ranked historical-audit candidates for one seed-refit displays deviations between predicted values and observed agreement frequencies. Consequently, $q_i$ is a decision score, not a formally calibrated posterior probability. Probability calibration or selective-risk guarantees would require a fresh, properly separated evaluation design.

\subsection{Size sensitivity and annotator variation}
\begin{figure}[t]
\centering\includegraphics[width=.92\textwidth]{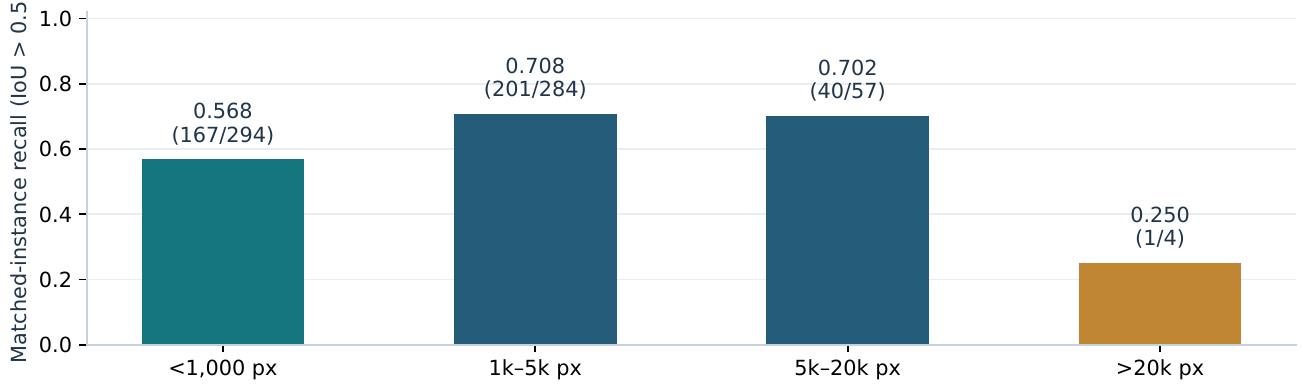}
\caption{Historical-audit matched-instance recall across source-pixel area strata (one-to-one IoU $>0.5$). The rightmost group contains only four expert objects, so its point estimate is unstable. Counts are pooled over available expert versions, not independent scene counts.}
\label{fig:size}
\end{figure}

Among the pooled expert-instance records, The full system recalls 167 of 294 instances smaller than 1,000 pixels (0.568), 201 of 284 between 1,000 and 5,000 pixels (0.708), and 40 of 57 between 5,000 and 20,000 pixels (0.702). Only one of four larger instances is matched; the denominator is far too small for a general statement. The sustained tiny-filament recall deficit points toward a real operating-point challenge. Yet unfiltered acceptance of faint or thin structures can trade false positives for recall without increasing PQ.

The historical audit contains 38 pairs of expert annotations of the same observation. Their mean pairwise local PQ is $0.4004$. This figure describes dataset-specific disagreement between available annotations; it is neither a hard performance ceiling nor directly comparable to full-system pooled PQ because the populations and reference relationships differ. Exploratory one-to-many and many-to-one overlaps indicate possible split/merge phenomena but have not been exhaustively adjudicated as distinct physical failures.

\section{Failure analysis and rejected alternatives}
A scientifically useful outcome of the historical development record is that apparently promising changes were not systematically beneficial under instance PQ. Table~\ref{tab:history} summarizes these interventions without introducing notebook version identifiers or treating heterogeneous evaluation populations as a single benchmark.

\begin{table}[t]
\centering\caption{Representative design alternatives and their supported interpretations. Numerical public milestones from different submitted recipes are not presented as controlled ablations.}
\label{tab:history}\small
\begin{tabularx}{\textwidth}{@{}p{35mm}X@{}}
\toprule
Design alternative & Observed limitation and interpretation \\
\midrule
Semantic masks and small detectors & Improving foreground coverage did not consistently recover distinct instance identities. \\
Native-only detection & Source-resolution detail was offset by cropping seams, duplicate detections, and weaker local PQ than the global branch. \\
Graph merges and thresholded ridge proposals & Baseline reconstruction mismatches initially produced an apparent gain that did not survive comparison with the preserved scored artifact. \\
Direct addition of curvilinear proposals & Local PQ fell by $0.002161$ relative to the full policy despite additional candidates. \\
Additional high-resolution and novelty-selective proposals & Best observed local changes were $+0.000323$ and $+0.000798$; neither met the recorded promotion criterion. \\
\bottomrule
\end{tabularx}
\end{table}

The historical public reports progressed non-monotonically from approximately $0.28$--$0.34$ for earlier experiments to $0.37$ and $0.38$ for subsequent multiscale and quality-gated configurations, before the archived $0.39$ output. These scores arose from different recipes and feedback rounds; they are not repeated measures of a single fixed model. A reported $+0.0488$ local improvement in an earlier action-ranking experiment was invalidated after discovering that the comparison baseline had been reconstructed incorrectly. Preserving the original submission checksum prevented this artifact from being interpreted as an algorithmic gain.

In two later candidate-mining experiments, a high-resolution detector alone yielded local PQ $0.321324$, while conservative integration changed the full pipeline from $0.458880$ to $0.459203$. Only 32 of 502 development proposals satisfied the relevant useful-uncovered-instance criterion (6.37\%). A separate novelty-credit ranking strategy identified 61 qualifying positives among 363 candidate examples (16.80\%); its most favorable local policy reached PQ $0.459678$. Both increments were below the archive's $0.004$ local-gain promotion cutoff, and no improved public competition result was established. These later comparisons were transcribed from saved execution logs rather than independently recalculated from original per-scene outputs for the current manuscript.

Equation~\eqref{eq:criterion} supplies a mechanistic interpretation: every additional instance increases the PQ denominator, and a visually plausible added mask is valuable only insofar as it increases total matched overlap enough to offset that cost. The negative results do not imply that higher-resolution or curvilinear methods are intrinsically ineffective, only that their measured incremental utility was insufficient in the examined policies.

\section{Discussion, limitations, and reproducibility}
The findings are consistent with a decomposed recognition process: complementary detector views provide candidate coverage; a learned score removes low-quality instances; and prompt-conditioned correction improves selected masks under a conservative acceptance rule. A notable feature of the study is that it reports components that do \emph{not} help, such as indiscriminate curve inclusion and weak novel-instance recovery. These observations are more informative than an unqualified leaderboard narrative because they expose the tradeoff among object detection, duplicate suppression, and boundary fidelity.

Six limitations bound the interpretation. \textbf{(1) Historical audit reuse:} methods and cutoffs were inspected across many iterations; the final 51 scenes are not untouched test data. \textbf{(2) No independent source-domain test:} performance has not been verified on new observing sites, times, or instruments. \textbf{(3) Partial training variance:} only quality-estimator refits, not the two deep detectors and both prompt refiners, have replicated seeds. \textbf{(4) Evaluator equivalence:} exact local-to-organizer PQ parity was not demonstrated. \textbf{(5) Scored-output regeneration:} the optional all-180-scene original-versus-regenerated check was not completed. \textbf{(6) Incomplete checkpoint release:} historical source notebooks and fingerprint records exist, but the working research-release bundle did not contain the original checkpoint bytes or stable public weight links.

The model inventory records seven checkpoint/estimator fingerprints, two 22.36-million-parameter YOLO11m detectors, a 13.75-million-parameter auxiliary prompt refiner, an approximately 0.99-million-parameter curve specialist, and a 13.75-million-parameter real-error refiner, plus serialized quality-estimator assets. The reported 13.89 seconds per scene was measured while running multiple method variants with shared caches; it is \emph{not} a valid standalone deployment-latency estimate. The reported peak of 0.91 GiB allocated PyTorch CUDA memory likewise belongs to that historical execution context, not a complete end-to-end memory benchmark.

\noindent\textbf{Data and code availability.} MAGFiLO observations and the competition instructions can be obtained from the original data publication and official challenge website \cite{magfilo,challenge}. Research code, configuration records, submission artifacts, and model resources may be requested from the corresponding author for research purposes, subject to challenge rules, third-party data licensing, and availability of the archived files. No public repository, complete downloadable checkpoint collection, or independently verified end-to-end re-inference package is claimed at the time of this preprint. Reasonable requests cannot substitute for the reproducibility checks noted above.

\noindent\textbf{Scientific scope.} The reported values measure agreement with expert-delimited \Halpha{} image structures. Neither physical completeness, magnetic chirality, temporal tracking, nor eruption prediction was evaluated. Annotation variability must be treated as a source of uncertainty rather than a license to ignore mistakes.

\section{Conclusion}
This study examines a fixed-checkpoint quality-aware multiscale system for solar filament instance segmentation on a reused MAGFiLO audit. The local analysis attributes meaningful component-policy differences to quality-based candidate selection and conditional mask refinement, while revealing that extra curve or novel-instance proposals do not automatically improve PQ. The original public submission has a reported rounded score of 0.39 and is distinct from the local audit estimates. Future work should validate against the official evaluator on an untouched temporal or observatory-level partition, independently retrain the core backbones, calibrate selection scores, and publish a complete checkpointed inference package. The central lesson is methodological: a convincing solar instance-segmentation result requires not only accurate masks, but trustworthy instance identity, frozen baselines, and precisely bounded evidence.

\section*{Author contributions and declarations}
\noindent\textbf{Author contributions.} Prithivraj Selvakumar and Lighittha PR contributed equally to conceptualization, methodology, software development, experimentation, formal analysis, interpretation, manuscript drafting, and revision.\\[3pt]
\noindent\textbf{Funding.} This research received no specific funding. Financial support identified in the challenge acknowledgments concerns the organizers and infrastructure, not direct research funding to the authors.\\[3pt]
\noindent\textbf{Competing interests.} The authors declare no competing interests.\\[3pt]
\noindent\textbf{Correspondence.} Correspondence and requests for research materials should be addressed to Lighittha PR.

\section*{Acknowledgments}
The organizers of the Solar Filament Segmentation Challenge 2026 and the MAGFiLO annotation contributors are gratefully acknowledged. The challenge is partially supported by the U.S. National Science Foundation (NSF) under grants 2209912 and 2433781 (CSE/OAC) and 2511630 (Astronomical Sciences/MPS), as stated in the official competition materials. This work uses GONG observations from the NSO Integrated Synoptic Program, managed by the National Solar Observatory, operated by the Association of Universities for Research in Astronomy under cooperative agreement with the NSF, with contributions from NOAA. GONG observing sites include Big Bear, High Altitude, Learmonth, Udaipur, Instituto de Astrof\'isica de Canarias, and Cerro Tololo.

\end{document}